\documentclass[letterpaper]{article}
\usepackage[preprint]{aaai2027}
\usepackage[hyphens]{url}
\usepackage{graphicx}
\usepackage{natbib}
\usepackage{caption}
\usepackage{amsmath}
\usepackage{amssymb}
\usepackage{multirow}
\usepackage{booktabs}
\copyrighttext{Author's accepted manuscript for AAAI-27. \copyright~2027 Association for the Advancement of Artificial Intelligence (www.aaai.org).}

\title{FPD-KG: LLM-Scored Frontier Posterior Distillation for Efficient Knowledge Graph Question Answering}
\author{
    Haihui Liu\textsuperscript{\rm 1},
    Yanzeng Li\textsuperscript{\rm 1}\thanks{Corresponding authors.},
    Jialun Zhong\textsuperscript{\rm 2},
    Wenhua Wang\textsuperscript{\rm 1}\footnotemark[1],
    Tian Wang\textsuperscript{\rm 1}
}

\affiliations{
    \textsuperscript{\rm 1}Beijing Normal University\\
    \textsuperscript{\rm 2}Peking University\\
    haihuiliu@mail.bnu.edu.cn, liyanzeng@bnu.edu.cn, cs\_wwh@bnu.edu.cn
}

\begin{document}

\maketitle

\begin{abstract}
Large language models (LLMs) provide strong semantic guidance for knowledge graph question answering (KGQA), but repeatedly invoking them during multi-hop reasoning introduces substantial inference latency and cost. Distilling this capability into a lightweight model is challenging: answer-only supervision does not guide local graph decisions, while single-path imitation is brittle because multiple answer-reaching trajectories can differ substantially in semantic quality. We propose \textbf{FPD-KG}, an LLM-scored \textbf{Frontier Posterior Distillation} framework for efficient KGQA. FPD-KG mines answer-reaching trajectories, uses a frozen LLM to assign graded semantic preferences over canonicalized trajectory units, and normalizes these preferences into a soft trajectory distribution. This distribution is projected onto the frontier actions and terminal candidates available to the student at inference time, providing supervision for both local reasoning decisions and complete candidate ranking. The resulting lightweight cross-encoder student performs standard inference without online LLM calls. For uncertain questions, an optional verifier can select only from the student's existing top-$K$ candidates. Experiments on MetaQA, WebQSP, ComplexWebQuestions, and GrailQA demonstrate competitive KGQA performance with substantially lower inference latency and no online LLM cost during standard inference.
\end{abstract}

\begin{links}
    \link{Code}{https://github.com/FPD-KG-Research/fpd-kg}
\end{links}

\section{Introduction}
Knowledge graph question answering (KGQA)~\cite{lan2021survey,ma2025llmkgqa} answers natural-language questions through executable reasoning over structured facts. Its central challenge is not merely retrieving relevant knowledge, but selecting the appropriate reasoning evidence from a rapidly expanding graph search space. In multi-hop and compositional questions, locally plausible relations may lead to irrelevant branches, omit necessary constraints, or reach the correct answer through incidental graph connectivity rather than semantically appropriate reasoning~\cite{talmor2018web,gu2021beyond, liu2026graph}.

Large language models (LLMs) provide strong semantic guidance for resolving such ambiguity. They have been used to plan relation paths~\cite{luo2024reasoning}, control graph search~\cite{luo2025kbqao1,sun2026searchgraph}, verify reasoning evidence~\cite{sui2025fidelis,luo2025graphconstrained}, and reason over KG-grounded candidates~\cite{mavromatis2025gnnrag}. However, keeping an LLM in the inference loop often requires repeated calls during graph expansion, candidate evaluation, or verification. The resulting computation and communication overhead introduces latency and serving cost, particularly in high-throughput, latency-sensitive, or resource-constrained applications~\cite{liang2026cooperative,liang2026latency}.

A practical alternative is to shift reusable LLM guidance from repeated inference to offline supervision. During training, an LLM can evaluate reasoning evidence and provide supervision for a compact student model. When many questions are answered over the same KG and task setting, this one-time cost can be amortized across subsequent queries. The trained student can then handle routine queries without online LLM calls, while constrained LLM verification is reserved for uncertain cases.

This shift raises a central question: \emph{what reasoning knowledge should be distilled?} Answer-level supervision provides no direct guidance for local graph decisions. Imitating a single answer-reaching trajectory is also unreliable because multiple executable trajectories may reach the same answer while differing substantially in semantic quality. Conversely, treating all answer-reaching trajectories equally introduces noisy supervision, since a path may reach the correct answer while following relations that do not match the question. Recent work has explored path informativeness and quality-aware multi-path supervision~\cite{gao2026pathise,lei2025qrdistill}, but typically selects, filters, or imitates individual reasoning traces, often for generative models. Such approaches do not explicitly preserve graded preferences across multiple executable trajectories and transfer them to the local decisions made by a lightweight KGQA student.

Our key insight is to represent LLM guidance as a soft distribution over answer-reaching trajectories and convert this global preference into supervision for the student's inference-time decisions. Based on this insight, we propose \textbf{FPD-KG}, an LLM-scored \textbf{Frontier Posterior Distillation} framework. FPD-KG first mines bounded executable trajectories and groups equivalent realizations into canonical units for consistent scoring. A frozen LLM evaluates how well each unit matches the question, and the resulting scores are normalized into an answer-conditioned soft distribution, termed the \emph{trajectory posterior}. FPD-KG then projects this distribution onto two types of student targets: \emph{frontier actions}, which denote the available next actions from partial reasoning states, and \emph{terminal candidates}, which are complete executable candidates whose denotations can be evaluated as possible answers. Actions and candidates supported by highly weighted trajectories receive stronger supervision, allowing the student to learn graded preferences rather than imitate a single reasoning path.

The resulting lightweight encoder-based student jointly learns local action selection and terminal-candidate ranking. Its standard inference path requires no online LLM calls. For uncertain questions, an optional constrained verifier may select from the student's existing top-$K$ candidates. This design provides a controlled accuracy--cost trade-off without restarting graph search, constructing new reasoning paths, or generating unconstrained answers.

We evaluate FPD-KG on MetaQA~\cite{zhang2018variational}, WebQSP~\cite{yih2016value}, ComplexWebQuestions~\cite{talmor2018web}, and GrailQA~\cite{gu2021beyond}, covering controlled multi-hop reasoning, Freebase QA, compositional constraints, and structurally diverse reasoning settings. FPD-KG achieves competitive KGQA performance without online LLM calls in its standard inference path, while substantially reducing inference latency. Selective verification further improves difficult cases under a bounded online LLM budget.

The main contributions are as follows:

\begin{itemize}
    \item To address the limitations of answer-only supervision, single-path imitation, and uniformly weighted answer-reaching trajectories, we introduce \textbf{frontier posterior distillation}. It preserves graded semantic preferences over multiple executable trajectories and transfers them into supervision over the local actions available to the student at inference time.

    \item Furthermore, to bridge offline supervision and inference-time decisions, we develop \textbf{FPD-KG}, which projects an LLM-scored, multiplicity-corrected trajectory distribution onto the frontier actions and terminal candidates of a lightweight encoder-based student. Standard inference requires no online LLM calls, with optional verification restricted to the student's top-$K$ candidates.

    \item We evaluate FPD-KG across four KGQA benchmarks, jointly evaluating answer quality, candidate coverage, conditional ranking, inference latency, supervision design, and selective online verification. The results demonstrate the effectiveness of trajectory-level preference distillation and characterize its accuracy--efficiency trade-offs.

\end{itemize}

\section{Related Work}

\subsection{Knowledge Graph Question Answering}

KGQA methods have traditionally followed semantic-parsing and graph-based reasoning paradigms. Semantic parsers~\cite{berant2013semantic,yih2016value,zhang2022crake} map natural-language questions to executable logical forms, query graphs, or programs. More recent systems~\cite{shu2022tiara,li2024flexkbqa,luo2024chatkbqa,agarwal2026pokgqa,wang2026seal} improve schema grounding and logical-form generation through multi-stage retrieval, constrained generation, or model adaptation. Graph-based approaches instead retrieve question-relevant subgraphs and reason over their entities, relations, or paths. ReaRev~\cite{mavromatis2022rearev}, UniKGQA~\cite{jiang2023unikgqa}, and NuTrea~\cite{choi2023nutrea} perform iterative neural reasoning over retrieved graph structures, making graph retrieval, multi-step decision making, and candidate ranking central components of KGQA.

Recent work further improves reasoning reliability through stronger retrieval and structural constraints. RAPL~\cite{yao2025rapl} uses rationalized path signals to improve graph-retriever generalization. OntGQA~\cite{shan2026ontgqa} constrains reasoning with ontology-derived type information, while OPI~\cite{shan2026opi} combines ontology-guided evidence retrieval with iterative path refinement. These methods primarily improve candidate construction and graph-search quality, rather than explicitly modeling graded semantic preferences among multiple executable trajectories that reach the same answer.

\subsection{LLM-Guided Reasoning over Knowledge Graphs}

LLMs have increasingly been used to plan relation paths, control graph search, retrieve evidence, verify reasoning steps, and generate answers over KGs~\cite{liu2026graph, zhong2026graph, zhan2024progressive}. RoG~\cite{luo2024reasoning} generates relation-path plans and grounds them in the KG before downstream reasoning. GNN-RAG~\cite{mavromatis2025gnnrag} replaces LLM-based graph retrieval with a lightweight GNN, but still passes
the retrieved evidence to an LLM for final reasoning. GCR~\cite{luo2025graphconstrained} constrains LLM decoding to KG-valid paths, while KBQA-o1~\cite{luo2025kbqao1} combines logical-form construction, environment interaction, and Monte Carlo tree search. FiDeLiS~\cite{sui2025fidelis} couples graph exploration with stepwise deductive verification. Although these methods improve grounding and reasoning reliability, an LLM remains involved in search, verification, or answer generation at inference time.

A closely related direction transfers graph-search behavior into a smaller model. Search-on-Graph-R1~\cite{sun2026searchgraph} trains a generative LLM through supervised fine-tuning and reinforcement learning over grounded KG-search trajectories. FPD-KG adopts a different strategy: it uses an LLM only during offline supervision to score executable trajectories, rather than training the student to generate complete search traces. The resulting soft trajectory distribution is projected into supervision for frontier-action selection and terminal-candidate ranking. The trained encoder-based student therefore performs standard inference without online LLM reasoning.

\begin{figure*}[t]
\centering
\includegraphics[width=0.94\textwidth]{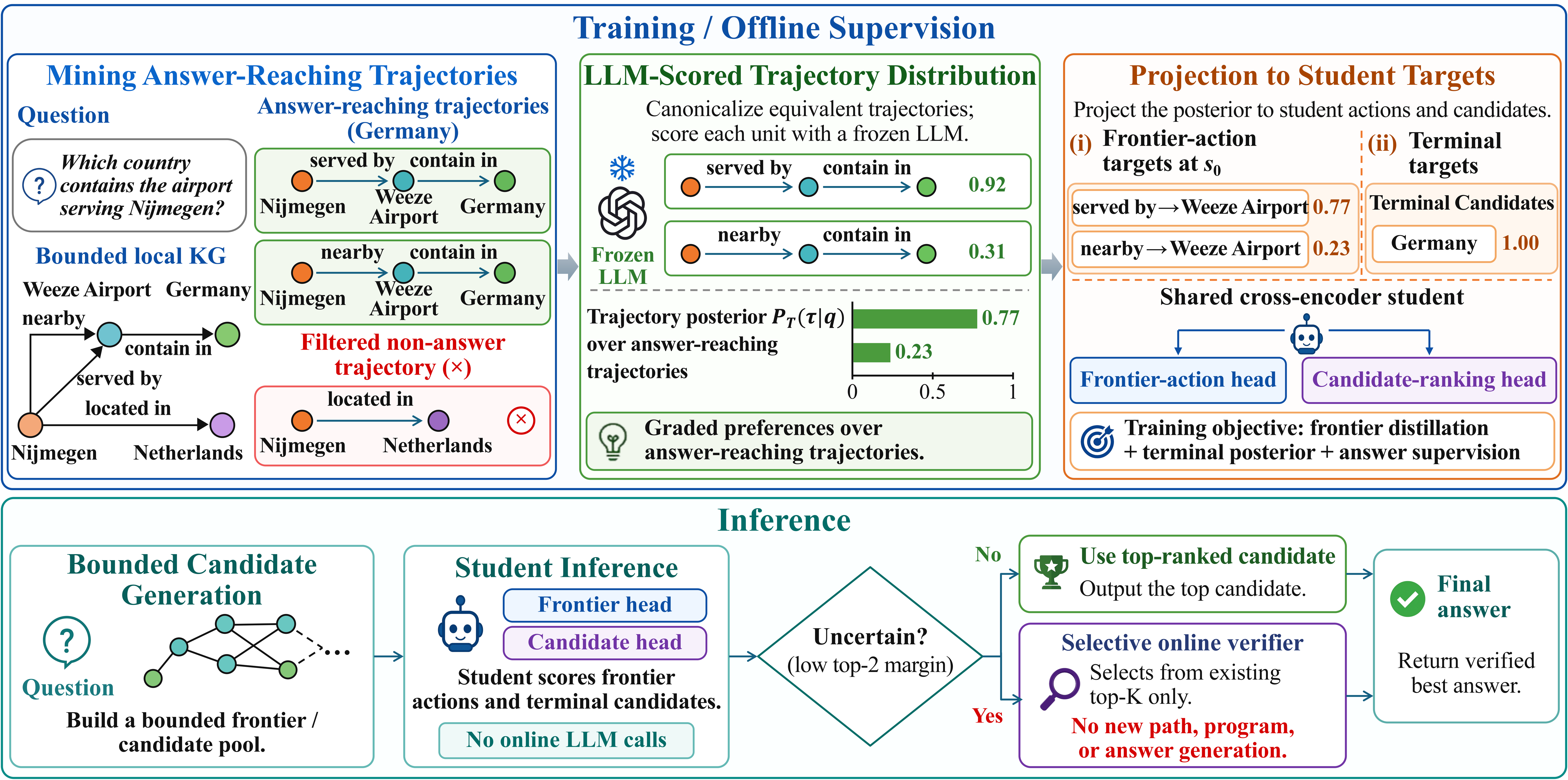}
\caption{
Overview of FPD-KG. During offline supervision, answer-reaching trajectories are mined and scored by a frozen LLM. The resulting trajectory distribution is projected into soft targets over the frontier actions and terminal candidates available to the student at inference time. The trained student answers questions without online LLM calls, while optional verification is restricted to its existing top-$K$ candidates.
}
\label{fig:overview}
\end{figure*}

\subsection{Path Supervision and Structured Distillation}

Reasoning-path annotations are rarely available in KGQA. Executable paths connecting topic entities to gold answers are therefore commonly used as weak supervision~\cite{luo2024reasoning,mavromatis2025gnnrag}. However, reaching a correct answer does not ensure that a path follows relations consistent with the question. Treating all answer-reaching paths as equally reliable can therefore introduce misleading training signals. Recent methods attempt to identify more informative paths. RAPL~\cite{yao2025rapl} uses path-derived signals to improve graph retrieval, while PathISE~\cite{gao2026pathise} learns a path-informativeness estimator from answer-level labels, selects pseudo-positive paths, and uses them to train an LLM relation-path generator. These methods demonstrate the importance of distinguishing useful reasoning evidence from less informative answer-reaching alternatives.

Reasoning-distillation methods similarly recognize that reasoning traces differ in usefulness. QR-Distill~\cite{lei2025qrdistill} filters and routes reasoning paths according to their estimated quality, while StepER~\cite{lee2025steper} transfers knowledge from individual reasoning steps in multi-step retrieval-augmented models. These approaches primarily select, route, or imitate reasoning traces. In contrast, FPD-KG constructs a multiplicity-corrected soft distribution over answer-reaching trajectories and projects this trajectory-level distribution into supervision for available next actions at partial reasoning states and for complete terminal candidates. This distribution-to-decision projection is the main distinction of FPD-KG.

\section{Method: FPD-KG}
\label{sec:method}

FPD-KG transfers semantic preferences from an offline LLM teacher to a lightweight cross-encoder student. As illustrated in Figure~\ref{fig:overview}, the framework has three training stages. First, a dataset-specific adapter mines bounded executable trajectories that reach a training answer. Second, a frozen LLM scores each canonical trajectory unit for compatibility with the question, yielding a soft distribution over answer-reaching trajectories. Third, this global trajectory distribution is projected into supervision for the local frontier actions and complete terminal candidates used by the student.

During standard inference, the student uses only the question, the knowledge graph, and the bounded search space constructed by the adapter. It performs graph expansion and candidate ranking without online LLM calls. For uncertain questions, an optional verifier may select from the student's existing top-$K$ candidates, but it cannot introduce new candidates or reasoning structures.

\subsection{Offline LLM-Scored Trajectory Distribution}
\label{sec:trajectory-posterior}

\paragraph{Answer-reaching trajectory mining.}
Let $\mathcal{G}=(\mathcal{E},\mathcal{R},\mathcal{F})$ be a knowledge graph, $\mathcal{E}_q$ the topic entities of question $q$, and $\mathcal{Y}_q$ its gold answer set. Under search budget $B_D$, adapter $D$ constructs a bounded set
$\mathcal{T}_D(q,\mathcal{E}_q,\mathcal{G})$ of executable paths or programs. For brevity, we write this set as $\mathcal{T}_D(q)$.

A trajectory $\tau$ consists of a sequence of adapter-level decisions
$(\bar{s}_t^\tau,\bar{a}_t^\tau)_{t=0}^{L_\tau-1}$ and has an execution
denotation $\operatorname{Ans}(\tau)$. During training, gold answers are used to retain trajectories whose denotations contain at least one correct answer:

\begin{equation}
\mathcal{T}_D^{+}(q,\mathcal{Y}_q)
=
\operatorname{Dedup}_D
\left\{
\tau\in\mathcal{T}_D(q):
\operatorname{Ans}(\tau)\cap\mathcal{Y}_q\neq\varnothing
\right\}.
\label{eq:successful-support}
\end{equation}
Here, \emph{answer-reaching} describes only the execution outcome; it does not guarantee that the trajectory follows relations consistent with the question. For example, a shortcut path may accidentally reach the correct answer. FPD-KG retains such alternatives at this stage and uses the LLM scores to distinguish their semantic quality. $\operatorname{Dedup}_D$ removes exact duplicate executions with the same adapter-level decision sequence and answer denotation.

\paragraph{Canonicalization and semantic scoring.}

Equivalent executable structures may differ in variable names or serialization order. FPD-KG maps each trajectory $\tau\in\mathcal{T}_D^{+}(q,\mathcal{Y}_q)$ to a canonical scoring unit $z=c_D(\tau)$. Canonicalization normalizes superficial representation differences while preserving information that affects execution semantics, including relation direction, operator order, binding structure, and constraint scope. Trajectories are assigned to the same unit only when their canonical representations are identical.

 Each canonical unit is serialized as $\operatorname{Ev}_D(z)$ and evaluated by a frozen LLM, which returns a scalar compatibility score $S_T(q,z)$. The score reflects how well the supplied executable structure matches the semantics of the question. The scoring protocol accepts only a validated scalar output; malformed responses are rejected. All accepted scores are cached before student training. Adapter-specific serialization and score-validation rules are provided in the accompanying code repository.

Let $\widehat{\mathcal{Z}}_D^{+}(q)$ denote the validated canonical units and $\widehat{\mathcal{T}}_D^{+}(q,\mathcal{Y}_q)$ their associated executable trajectories. Questions for which no canonical unit passes validation receive no LLM-derived trajectory supervision.

\paragraph{Soft trajectory distribution.}
FPD-KG first normalizes the compatibility scores into a probability distribution over canonical units. The temperature $\tau_{0,D}$ controls how strongly the distribution concentrates on highly scored units. The probability assigned to each canonical unit is then divided uniformly among its associated trajectory realizations. Let $n_D(z,q)=|\{\tau\in\widehat{\mathcal{T}}_D^{+}:c_D(\tau)=z\}|$ denote the number of validated trajectories represented by canonical unit $z$. We define the teacher distribution as

\begin{equation}
\begin{aligned}
P_T(z\mid q)
&=
\operatorname{softmax}_{z\in\widehat{\mathcal{Z}}_D^{+}(q)}
\left(\frac{S_T(q,z)}{\tau_{0,D}}\right),\\
P_T(\tau\mid q)
&=
\frac{P_T(c_D(\tau)\mid q)}
     {n_D(c_D(\tau),q)} .
\end{aligned}
\label{eq:trajectory-posterior}
\end{equation}

The second line prevents duplicated realizations from receiving excessive total probability. Suppose two canonical units receive the same semantic score, but one is represented by five equivalent trajectories and the other by only one. Assigning the full unit probability to every trajectory would give the first reasoning structure five times more total weight solely because it has more realizations. By dividing the unit probability among its member trajectories, FPD-KG guarantees $\sum_{\tau:c_D(\tau)=z}P_T(\tau\mid q)=P_T(z\mid q)$. The total probability assigned to a canonical reasoning structure therefore depends on its semantic compatibility score rather than on the number of equivalent realizations generated by the adapter.

We call $P_T(\tau\mid q)$ the \emph{trajectory posterior} because it is defined over trajectories that have already been conditioned on reaching a training answer and is then reweighted according to semantic compatibility. This is an operational name for an answer-conditioned soft distribution, not a Bayesian posterior. The temperature $\tau_{0,D}$ is selected on development data and fixed before test evaluation.

\subsection{Projection to Inference-Time Targets}
\label{sec:posterior-projection}

The trajectory posterior is defined over complete answer-reaching trajectories generated offline, whereas the student makes decisions within a bounded inference-time search space. FPD-KG therefore converts the trajectory-level distribution into two complementary targets: a \emph{frontier-action target} over the available next actions at partial reasoning states, and a \emph{terminal-candidate target} over complete executable candidates.

\paragraph{Inference-time search space.}
For each question, adapter $D$ constructs a bounded state set $\mathcal{S}_D(q)$, an action set $\mathcal{A}_D(s,q)$ for each state, and a terminal candidate pool $\mathcal{C}_q$. These states, actions, and candidates are generated using only the question, the knowledge graph, and the fixed search budget $B_D$. Gold answers, teacher scores, and answer-conditioned trajectories are used to construct training targets but never add states, actions, or candidates that the student could not construct at inference time.

\paragraph{Frontier-action projection.}
The adapter mapping $\Pi_D$ maps each offline trajectory decision $(\bar{s}_t^\tau,\bar{a}_t^\tau)$ to its corresponding student state--action pair $(s,a)$. A decision that cannot be represented in the
student's inference-time search space is mapped to $\bot$ and omitted.

A trajectory distributes its probability uniformly across its decisions, so a longer trajectory does not receive more supervision merely because it contains more steps. Its contribution to state--action pair $(s,a)$ is $\omega_D^\tau(s,a)$. Contributions from all trajectories are then accumulated and normalized:

\begin{equation}
\begin{aligned}
\omega_D^\tau(s,a)
&=
\frac{1}{L_\tau}
\sum_{t=0}^{L_\tau-1}
\mathbf{1}
\left[
\Pi_D(q,\bar{s}_t^\tau,\bar{a}_t^\tau)=(s,a)
\right],\\
\mu_T(s,a\mid q)
&=
\frac{\bar{\mu}_T(s,a\mid q)}
     {\rho_q^{\mathrm{front}}}
=\frac{\sum_{\tau\in\widehat{\mathcal{T}}_D^{+}}
P_T(\tau\mid q)
\omega_D^\tau(s,a)} {\sum_{s,a}\bar{\mu}_T(s,a\mid q)}.
\end{aligned}
\label{eq:frontier-projection}
\end{equation}

Here, $\rho_q^{\mathrm{front}}\in[0,1]$ is the fraction of trajectory-decision mass that can be represented by the student's state and action space. Questions with $\rho_q^{\mathrm{front}}=0$ receive no frontier target.

For questions with nonzero retained mass, the normalized target directly weights the local action loss:
\begin{equation}
\mathcal{L}_{\mathrm{FPD}}(q)
=
-
\sum_{s,a}
\mu_T(s,a\mid q)
\log\pi_\theta(a\mid s,q).
\label{eq:frontier-loss}
\end{equation}

Because $\pi_\theta(a\mid s,q)$ is normalized only among actions available from the same state, this objective trains local action preferences rather than an explicit ranking across different states. An action receives greater weight when it is shared by several highly scored trajectories, without forcing the student to imitate a single path.

\paragraph{Terminal-candidate projection.}

The same trajectory posterior is also projected onto complete candidates. Let $\alpha_D(c\mid\tau,q)\in[0,1]$ denote the fraction of the terminal outputs associated with trajectory $\tau$ that map to candidate $c\in\mathcal{C}_q$. The attribution is uniform when a trajectory has multiple equivalent terminal outputs, is zero when no corresponding candidate exists, and satisfies $\sum_{c\in\mathcal{C}_q}\alpha_D(c\mid\tau,q)\leq 1$. Adapter-specific terminal mappings are provided in the accompanying code repository.

The unnormalized and normalized terminal targets are
\begin{equation}
\begin{aligned}
\bar{\nu}_T(c\mid q)
&=
\sum_{\tau\in\widehat{\mathcal{T}}_D^{+}}
P_T(\tau\mid q)\,
\alpha_D(c\mid\tau,q),\\
\kappa_q^{\mathrm{post}}
&=
\sum_{c\in\mathcal{C}_q}
\bar{\nu}_T(c\mid q),\qquad
\widetilde{\nu}_T(c\mid q)
=
\frac{\bar{\nu}_T(c\mid q)}
     {\kappa_q^{\mathrm{post}}}.
\end{aligned}
\label{eq:terminal-projection}
\end{equation}

Here, $\kappa_q^{\mathrm{post}}\in[0,1]$ measures how much of the terminal trajectory probability is represented in the student's candidate pool. Questions with $\kappa_q^{\mathrm{post}}=0$ receive no terminal-candidate target. The two projections thus transfer the same trajectory-level preference at complementary granularities: the next action selected from a partial state and the complete candidate ranked as the final answer.

\subsection{Student Training and Inference}
\label{sec:student-optimization}

\paragraph{Student scoring.}

FPD-KG uses a shared cross-encoder with separate frontier-action and candidate-ranking heads. For frontier scoring, the encoder jointly processes the question and a serialized state--action pair; for candidate scoring, it jointly processes the question and the candidate representation $x_c$. The pooled contextual representation is passed to the corresponding head, producing $f_\theta(q,s,a)$ for action $a$ at state $s$ and $g_\theta(q,c,x_c)$ for candidate $c\in\mathcal{C}_q$. The resulting distributions are $\pi_\theta(\cdot\mid s,q)=
\operatorname{softmax}_{a\in\mathcal{A}_D(s,q)}f_\theta(q,s,a)$ and
$p_\theta(\cdot\mid q,\mathcal{C}_q)=
\operatorname{softmax}_{c\in\mathcal{C}_q}g_\theta(q,c,x_c)$.

Depending on the adapter, the frontier policy either guides bounded graph expansion or acts as an auxiliary training signal, while the candidate head produces the final ranking.

\paragraph{Joint training.}
A candidate is answer-positive when $y_q(c)=\mathbf{1}[
\operatorname{Den}(c)\cap\mathcal{Y}_q\neq\varnothing]$. For questions with at least one positive candidate, these labels are normalized as $\widetilde{y}_q(c)=y_q(c)/\sum_{c'\in\mathcal{C}_q}y_q(c')$. All other candidates remain in the softmax denominator and provide negative supervision.

Let $\mathcal{D}_{\mathrm{front}}$ contain questions with $\rho_q^{\mathrm{front}}>0$, $\mathcal{D}_{\mathrm{post}}$ questions with $\kappa_q^{\mathrm{post}}>0$, and $\mathcal{D}_{\mathrm{ans}}$ questions with at least one answer-positive candidate. For $\operatorname{CE}_q(r,p)
=
-\sum_{c\in\mathcal{C}_q}r(c)\log p(c)$,
the three training objectives are

\begin{equation}
\begin{aligned}
\mathcal{L}_{\mathrm{FPD}}
&=
\mathbb{E}_{q\in\mathcal{D}_{\mathrm{front}}}
\left[
\mathcal{L}_{\mathrm{FPD}}(q)
\right],\\
\mathcal{L}_{\mathrm{post}}
&=
\mathbb{E}_{q\in\mathcal{D}_{\mathrm{post}}}
\left[
\kappa_q^{\mathrm{post}}\,
\operatorname{CE}_q
\bigl(
\widetilde{\nu}_T(\cdot\mid q),
p_\theta(\cdot\mid q)
\bigr)
\right],\\
\mathcal{L}_{\mathrm{ans}}
&=
\mathbb{E}_{q\in\mathcal{D}_{\mathrm{ans}}}
\left[
\operatorname{CE}_q
\bigl(
\widetilde{y}_q,
p_\theta(\cdot\mid q)
\bigr)
\right].
\end{aligned}
\label{eq:training-losses}
\end{equation}

Each expectation denotes uniform empirical averaging over the corresponding question subset. The complete objective is
\begin{equation}
\mathcal{L}_{\mathrm{student}}
=
\lambda_{\mathrm f}\mathcal{L}_{\mathrm{FPD}}
+
\lambda_{\mathrm p}\mathcal{L}_{\mathrm{post}}
+
\lambda_{\mathrm a}\mathcal{L}_{\mathrm{ans}}.
\label{eq:student-objective}
\end{equation}

The frontier loss trains local next-action preferences, the terminal-posterior loss trains complete candidate ranking, and the answer loss supplies conventional answer-level supervision. The frontier target is renormalized within each question and averaged uniformly, so $\rho_q^{\mathrm{front}}$ is treated as a coverage statistic rather than a confidence weight. In contrast, $\kappa_q^{\mathrm{post}}$ weights the terminal loss because it measures how much of the global terminal probability survives candidate-pool truncation. All loss weights are selected on development data and fixed before test evaluation.

\paragraph{Inference with optional verification.}
At inference, the adapter applies the same construction rules and search budget used during training, using only the question and the knowledge graph. The frontier-action head may guide bounded graph expansion, depending on the adapter, and the candidate-ranking head scores the resulting terminal candidates. The denotation of the highest-scoring candidate $c_{(1)}$ is returned as the answer. No gold answer, teacher score, trajectory posterior, or other teacher-derived information is used, and standard inference requires no online LLM calls.

When selective online verification is enabled, uncertainty is measured by the top-two candidate-score margin $m(q)=g_\theta(q,c_{(1)},x_{c_{(1)}})-g_\theta(q,c_{(2)},x_{c_{(2)}})$. The verifier is triggered when $m(q)\leq\delta_{D,b}$, where $\delta_{D,b}$ is calibrated on development data and fixed before testing. It may select only from the student's existing top-$K$ candidates; invalid outputs fall back to $c_{(1)}$. The verifier cannot introduce a new candidate, path, program, logical form, or free-form answer.

\begin{table}[t]
\centering
\small
\setlength{\tabcolsep}{4pt}
\begin{tabular}{lccccc}
\toprule
\multirow{2}{*}{Method}&\multirow{2}{*}{Online LLM}&\multicolumn{2}{c}{WebQSP}&
\multicolumn{2}{c}{CWQ}
\\
\cmidrule(lr){3-4}
\cmidrule(lr){5-6}
& & H@1 & F1 & H@1 & F1 \\
\midrule
ReaRev$^\ast$ & No & 76.4 & 70.9 & 52.9 & 47.8 \\
UniKGQA$^\ast$ & No & 77.2 & 72.2 & 51.2 & 49.0 \\
NuTrea$^\ast$ & No & 77.4 & 72.7 & 53.6 & 49.5 \\
\midrule
RoG$^\dagger$ & Yes & 78.3 & 67.0 & 57.8 & 56.2 \\
GNN-RAG$^\dagger$ & Yes & 76.2 & 69.2 & 60.5 & 58.3 \\
GCR$^\dagger$ & Yes & 82.9 & 69.8 & 59.1 & 57.1 \\
PathISE$^\ast$ & Yes & \textbf{86.8} & \textbf{81.3} & 63.4 & 61.5\\
\midrule
\textbf{FPD-KG} & \textbf{No} & 78.8 & 75.4 & \textbf{67.6} & \textbf{64.5} \\
\bottomrule
\end{tabular}
\caption{
Main KGQA results on WebQSP and CWQ (\%). FPD-KG results are means over three independent runs. ``Online LLM'' indicates whether an LLM participates in test-time search, verification, or answer generation.
}
\label{tab:main-results}
\end{table}

\section{Experiments}

\label{sec:experiments}

We evaluate FPD-KG through four research questions:
\textbf{RQ1}: How does FPD-KG perform under different KGQA regimes without online LLM calls?
\textbf{RQ2}: What inference efficiency, offline supervision cost, and candidate-space bottlenecks does FPD-KG exhibit?
\textbf{RQ3}: How do trajectory weighting, frontier supervision, and terminal posterior supervision contribute to performance?
\textbf{RQ4}: Can selective online verification improve difficult cases under a bounded LLM budget?

\begin{table*}[t]
\centering
\small
\setlength{\tabcolsep}{5pt}
\begin{tabular}{lcccccccc}
\toprule
Dataset & H@1& MRR& Cov.& Cond. H@1& Student lat.& Online LLM lat.& Speedup& Online LLM cost/Q \\
\midrule
CWQ & 67.6 & 71.8 & 83.0 & 81.4 & 0.955s & 15.9s & $16.66\times$ & \$0.04231 \\
WebQSP & 78.8 & 82.2 & 93.5 & 84.3 & 0.868s & 28.0s & $32.26\times$ & \$0.01662 \\
GrailQA & 52.8 & 59.1 & 81.8 & 64.5 & 0.969s & 54.7s & $56.43\times$ & \$0.08479 \\
MetaQA-1hop & 97.3 & 98.2 & 100.0 & 97.3 & 0.300s & 13.9s & $46.32\times$ & \$0.00722 \\
MetaQA-2hop & 99.8 & 99.9 & 100.0 & 99.8 & 0.322s & 21.7s & $67.31\times$ & \$0.01577 \\
MetaQA-3hop & 98.8 & 98.9 & 100.0 & 98.8 & 0.313s & 18.4s & $58.86\times$ & \$0.01246 \\
\bottomrule
\end{tabular}
\caption{
Answer quality, candidate coverage, and inference efficiency without online LLM calls. Latency is measured end to end per query. FPD-KG incurs no online LLM cost during standard inference.
}
\label{tab:efficiency}
\end{table*}

\subsection{Experimental Setup}

\paragraph{Datasets and metrics.}
We evaluate FPD-KG on MetaQA, WebQSP, ComplexWebQuestions (CWQ), and GrailQA, covering controlled multi-hop reasoning, Freebase QA, compositional constraints, and structurally diverse questions. We report H@1, answer F1, and MRR. H@1 measures whether the top-ranked candidate is correct, MRR uses the reciprocal rank of the first correct candidate, and F1 evaluates the precision and recall of the executed answer set.

To distinguish candidate-construction failures from ranking errors, we also report \emph{candidate coverage} (Cov.), defined as the fraction of questions whose inference-time candidate pool contains at least one correct candidate. Conditional H@1 is computed only on questions with a correct candidate in the pool.

\paragraph{Baselines.}
We compare with representative KGQA models that do not use an LLM during inference, including ReaRev~\cite{mavromatis2022rearev}, UniKGQA~\cite{jiang2023unikgqa}, and NuTrea~\cite{choi2023nutrea}, and with LLM-based systems including RoG~\cite{luo2024reasoning}, GNN-RAG~\cite{mavromatis2025gnnrag}, GCR~\cite{luo2025graphconstrained}, and PathISE~\cite{gao2026pathise}. Results reproduced under our evaluation setting are marked with $\dagger$, whereas values taken directly from the corresponding publications are marked with $^\ast$.

\paragraph{Implementation.}
FPD-KG uses a 110M-parameter BERT-base cross-encoder. A shared encoder feeds separate frontier-action and candidate-ranking heads, both of which perform discriminative scoring rather than autoregressive generation. All LLM trajectory scores are generated, validated, and cached before student training. During inference, the student has no access to gold answers, teacher scores, trajectory distributions, or other teacher-derived targets. For each verification budget, the score-margin threshold is selected on the development set and fixed before test evaluation. FPD-KG results are averaged over three independent runs. Prompt templates, hyperparameters, search budgets, candidate-construction rules, and hardware details are provided in the accompanying code repository.

\begin{table*}[t]
\centering
\small
\setlength{\tabcolsep}{5pt}
\begin{tabular}{lcccccccc}
\toprule
\multirow{2}{*}{Variant} & \multicolumn{2}{c}{CWQ} & \multicolumn{2}{c}{WebQSP} & \multicolumn{2}{c}{GrailQA} & \multicolumn{2}{c}{MetaQA-2hop} \\
\cmidrule(lr){2-3}
\cmidrule(lr){4-5}
\cmidrule(lr){6-7}
\cmidrule(lr){8-9}
& H@1 & MRR & H@1 & MRR & H@1 & MRR & H@1 & MRR \\
\midrule
Answer-only
& 51.2 & 57.4
& 60.1 & 68.4
& 44.6 & 52.0
& 94.0 & 95.7
\\
Answer + Terminal Posterior
&64.9 &68.5
&72.2 &77.5
&47.4 &53.5
&96.4 &97.1
\\
Hard Top-1 Trajectory
& 62.8 & 67.6
& 70.6 & 77.2
& 45.4 & 52.2
& 94.7 & 95.3
\\
Uniform Trajectory Posterior
& 52.9 & 58.8
& 58.1 & 64.4
& 40.8 & 47.7
& 88.0 & 89.0
\\
Heuristic Trajectory Posterior
& 60.0 & 64.9
& 63.6 & 70.5
& 48.4 & 55.3
& 94.3 & 95.9
\\
LLM Soft Frontier Posterior
& 65.2 & 68.9
& 75.2 & 79.0
& 50.8 & 57.6
& 97.0 & 97.6
\\
\midrule
\textbf{Full FPD-KG}
& \textbf{67.6} & \textbf{71.8}
& \textbf{78.8} & \textbf{82.2}
& \textbf{52.8} & \textbf{59.1}
& \textbf{99.8} & \textbf{99.9}
\\
\bottomrule
\end{tabular}
\caption{Ablations of supervision and trajectory weighting with fixed architecture, candidate pools, and search budgets.}
\label{tab:ablation}
\end{table*}

\subsection{Main Results}
\label{sec:main-results}

Table~\ref{tab:main-results} compares FPD-KG with representative KGQA systems on WebQSP and CWQ. On WebQSP, FPD-KG obtains $78.8$ H@1 and $75.4$ F1 without using an LLM during inference. Although its H@1 remains below the strongest LLM-based systems, it provides competitive answer quality using a 110M-parameter BERT-base cross-encoder.

On CWQ, FPD-KG reaches $67.6$ H@1 and $64.5$ F1, outperforming all listed baselines on both metrics. Relative to PathISE, FPD-KG improves H@1 and F1 by $4.2$ and $3.0$ percentage points, respectively, while removing online LLM reasoning. These results indicate that graded trajectory supervision is particularly useful for compositional questions, where several executable paths may reach the same answer but differ in how well they express the question constraints.

\subsection{Inference Efficiency and Support Diagnostics}
\label{sec:efficiency-results}

Table~\ref{tab:efficiency} shows that FPD-KG reduces mean end-to-end latency by $16.66$--$67.31\times$ relative to the corresponding online LLM pipelines. The student latency includes bounded candidate construction and candidate ranking, rather than model scoring alone.

WebQSP achieves $93.5\%$ candidate coverage and $84.3\%$ conditional H@1, indicating that most correct answers are present in the candidate pool and that the remaining errors primarily involve ranking. CWQ has lower candidate coverage ($83.0\%$), although its conditional H@1 remains $81.4\%$. GrailQA is more difficult: its $81.8\%$ candidate coverage and $64.5\%$ conditional H@1 show that errors arise from both missing correct candidates and ambiguity among the available candidates.

On MetaQA, the student maintains $97.3$--$99.8\%$ H@1 across one-, two-, and three-hop settings, with complete candidate coverage in every case. These results show that FPD-KG remains effective across benchmark variants with different reasoning depths.

\paragraph{Offline supervision cost and amortization.}
FPD-KG does not eliminate LLM usage during training. Instead, it incurs a bounded one-time cost to score and cache the trajectory units used for distillation. Across the four benchmarks, constructing the trajectory distributions required 9,083 API calls, 6.71M tokens, 16.32 hours, and \$76.79 in total. The resulting supervision is constructed once and is neither used nor recomputed during standard inference.

For $N$ served queries, the offline LLM cost contributes an amortized $C_{\mathrm{off}}^{\mathrm{LLM}}/N$ per query and therefore decreases as the number of queries grows. Using the dataset-level scoring calls and the two online LLM calls per test question reported for PathISE~\cite{gao2026pathise}, the one-time call count is amortized after 518 WebQSP queries or 284 CWQ queries.

\subsection{Ablation Study}
\label{sec:ablation}

Table~\ref{tab:ablation} examines whether frontier-action and terminal-posterior supervision provide complementary information and how the frontier-action target should be constructed. Answer + Terminal Posterior removes $\mathcal{L}_{\mathrm{FPD}}$, whereas LLM Soft Frontier Posterior removes $\mathcal{L}_{\mathrm{post}}$; Full FPD-KG combines both objectives with answer supervision. For Hard Top-1, Uniform, Heuristic, and LLM Soft Frontier, terminal-posterior supervision is removed and only the frontier-action target is changed.

\paragraph{Frontier and terminal supervision.}
Adding only terminal posterior supervision improves H@1 over Answer-only by $13.7$, $12.1$, $2.8$, and $2.4$ points on CWQ, WebQSP, GrailQA, and MetaQA-2hop, respectively. Using LLM Soft Frontier Posterior alone produces gains of $14.0$, $15.1$, $6.2$, and $3.0$ points. Thus, supervision for local decisions available at inference provides information that is not captured by complete-candidate supervision alone.

Combining both signals gives the best result on every benchmark. Full FPD-KG exceeds Answer + Terminal Posterior by $2.7$--$6.6$ H@1 points and LLM Soft Frontier Posterior by $2.0$--$3.6$ points. The two objectives therefore play complementary roles: frontier distillation guides local action selection, whereas terminal posterior supervision directly shapes complete candidate ranking.

\paragraph{Trajectory weighting.}
LLM Soft Frontier Posterior outperforms Hard Top-1 by $2.3$--$5.4$ H@1 points across the four datasets, showing that graded preferences over multiple answer-reaching trajectories are more effective than committing to one trajectory. Uniform weighting is substantially weaker and falls below Answer-only on WebQSP, GrailQA, and MetaQA-2hop, indicating that reaching a correct answer does not make every path equally suitable for supervision. Heuristic weighting improves over uniform weighting but remains below LLM-based weighting on every benchmark, showing that the gain does not arise merely from assigning non-uniform weights.

MRR follows the same overall trend. Full FPD-KG improves MRR over Answer-only by $14.4$, $13.8$, $7.1$, and $4.2$ points on CWQ, WebQSP, GrailQA, and MetaQA-2hop, respectively. The agreement between H@1 and MRR indicates a broader improvement in candidate ranking rather than an isolated change at rank one.

\subsection{Selective Online Verification}
\label{sec:low-api-results}

\begin{figure}[t]
\centering
\includegraphics[width=0.99\columnwidth]{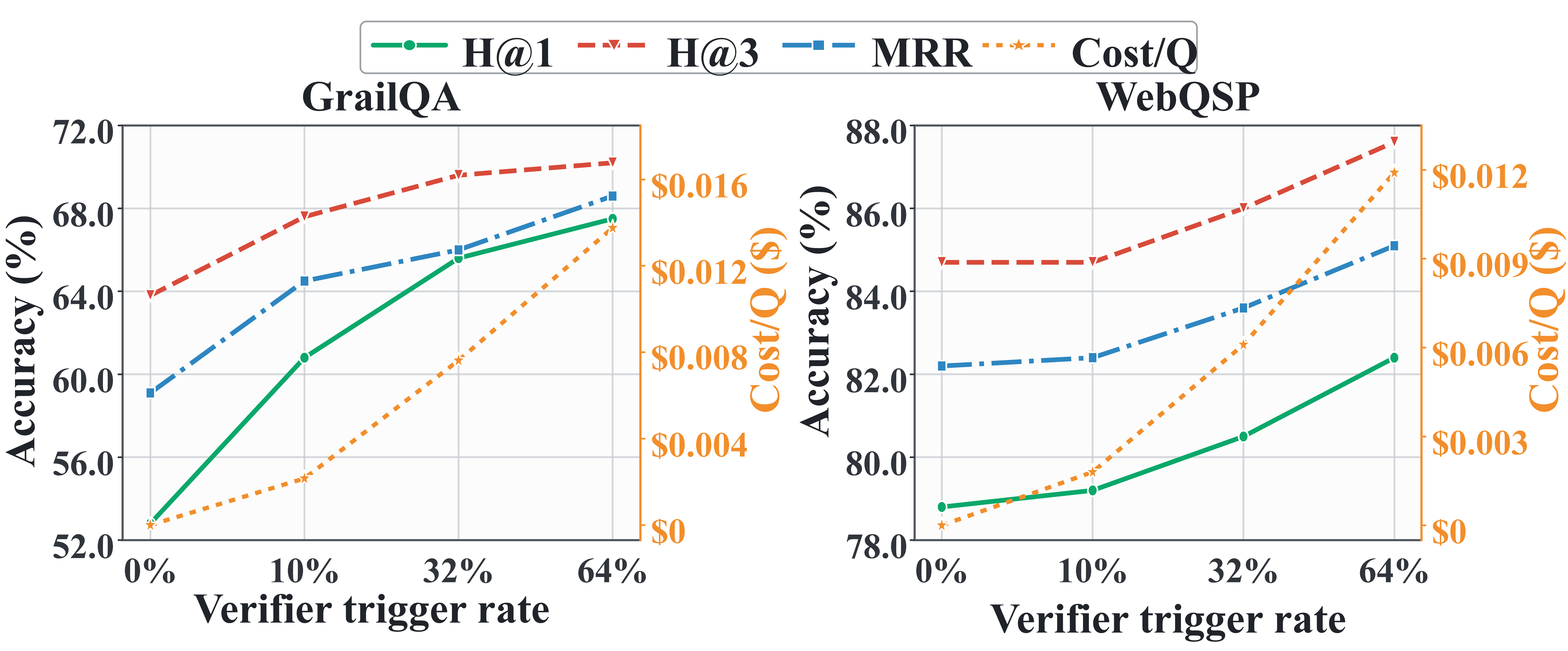}
\caption{
Accuracy--cost trade-off under selective online verification. The verifier selects only from the student's top-$K$ candidates. Without verification, online LLM cost is zero.
}
\label{fig:low-api}
\end{figure}

Figure~\ref{fig:low-api} evaluates the accuracy--cost trade-off obtained by selectively invoking the constrained verifier. On WebQSP, trigger rates of approximately $10\%$, $32\%$, and $64\%$ increase H@1 from $78.8$ to $79.2$, $80.5$, and $82.4$, respectively. The gain is larger on GrailQA: H@1 rises from $52.8$ to $60.8$ at a $10\%$ trigger rate and reaches $67.5$ at $64\%$.

This difference is consistent with the candidate-space diagnostics in
Table~\ref{tab:efficiency}. GrailQA has moderate candidate coverage but substantially lower conditional H@1, leaving many questions for which a correct candidate is already present but misranked by the student. Selective verification can correct such ranking errors. However, because the verifier can only select from the student's existing top-$K$ candidates, it cannot recover an answer absent from the candidate pool.

\section{Conclusion}
\label{sec:conclusion}

We presented FPD-KG, which distills offline LLM preferences over
answer-reaching trajectories into supervision for local next-action selection and terminal-candidate ranking. The resulting cross-encoder student performs bounded KG reasoning without online LLM calls, while a constrained verifier selectively handles uncertain questions using only the student's existing top-$K$ candidates. Across four KGQA benchmarks, FPD-KG maintains competitive answer quality while substantially reducing inference latency and eliminating online LLM cost during standard inference. The results further show that remaining errors reflect both candidate coverage and ranking ambiguity, motivating improved candidate construction and better-calibrated verification policies.

\section*{Acknowledgments}
The above work was supported in part by the Joint Funds of the National Natural Science Foundation of China under Grant U25A20436, the Guangdong S\&T Programme (No. 2025B0101120006), the National Natural Science Foundation of China (NSFC) (62372047), the Foundation of Yunnan Key Laboratory of Service Computing (YNSC26202), the Supplemental Funds for Major Scientific Research Projects of Beijing Normal University, Zhuhai (ZHPT2023002), the Fundamental Research Funds for the Central Universities, Guangdong Province Educational Science Planning Research Project under 2025JKZG069, Higher Education Research Topics of Guangdong Association of Higher Education in the 14th Five-Year Plan under 24GYB207, the Young Scientists Fund (Category C) of the National Natural Science Foundation of China (NSFC) (62602061), and the Natural Science Foundation of Guangdong Province (2026A1515011243).

\bibliography{aaai2027}

\end{document}